\pdfoutput=1
\documentclass[letterpaper]{article} % DO NOT CHANGE THIS
\usepackage{aaai2027}  % DO NOT CHANGE THIS
\nocopyright
\usepackage[hyphens]{url}  % DO NOT CHANGE THIS
\usepackage{graphicx} % DO NOT CHANGE THIS
\usepackage{natbib}  % DO NOT CHANGE THIS AND DO NOT ADD ANY OPTIONS TO IT
\usepackage{caption} % DO NOT CHANGE THIS AND DO NOT ADD ANY OPTIONS TO IT
\usepackage{algorithm}
\usepackage{algorithmic}

\usepackage{newfloat}
\usepackage{listings}
\DeclareCaptionStyle{ruled}{labelfont=normalfont,labelsep=colon,strut=off} % DO NOT CHANGE THIS
\floatstyle{ruled}
\newfloat{listing}{tb}{lst}{}
\floatname{listing}{Listing}

\usepackage{booktabs}

\usepackage{multirow}
\usepackage{array}
\usepackage{tabularx}

\usepackage{amsmath}
\usepackage{amssymb}

\usepackage{cleveref}
\usepackage{arydshln}

\newcommand{\CLA}[1]{\textbf{#1}}
\newcommand{\CLB}[1]{\textit{#1}}

\title{Evaluating MLLM Self-Awareness via Sensorimotor Agency Matching}
\author{
    Shengyu Guo\textsuperscript{\rm 1,\rm 2},
    Geshan Xu\textsuperscript{\rm 3},
    Tongrui Ye\textsuperscript{\rm 4},
    Jianbo Zhang\textsuperscript{\rm 1},
    Chunyi Li\textsuperscript{\rm 1,\rm 2}\corresponding
}
\affiliations{
    \textsuperscript{\rm 1}Shanghai Jiao Tong University\\
    \textsuperscript{\rm 2}Shanghai AI Laboratory\\
    \textsuperscript{\rm 3}Beijing University of Posts and Telecommunications\\
    \textsuperscript{\rm 4}Tongji University\\
    sy-guo@sjtu.edu.cn, lcysyzxdxc@sjtu.edu.cn
}

\begin{document}

\maketitle

\begin{abstract}
Recent advances in Multimodal Large Language Models (MLLMs) have enabled increasingly sophisticated perception, reasoning, and embodied interaction. Yet whether these systems possess any functional form of self-awareness remains largely unexplored. Inspired by developmental psychology, we introduce an operational definition of MLLM self-awareness termed Sensorimotor Agency Matching: the capability to infer both who am I and how do I act by aligning internal intentions with their externally observable consequences. We instantiate this formulation into a comprehensive evaluation framework comprising a multi-testbed suite spanning controlled 2D worlds, adversarial multi-agent environments, and realistic 3D simulations, together with a progressive three-level protocol assessing Discovery, Robustness, and Alignment. Experiments across contemporary MLLMs reveal substantial gaps between multimodal competence and embodied self-awareness. Our findings expose significant limitations in current MLLMs and highlight embodied self-awareness as an unresolved challenge for future multimodal agents.
\end{abstract}

\begin{links}
    \link{Project}{https://fflahm.github.io/vk-self-page}
    \link{Code}{https://github.com/fflahm/Sensorimotor-Agency-Matching}
\end{links}

\section{Introduction}
Recent advances in Multimodal Large Language Models (MLLMs) have driven remarkable progress in visual perception, multimodal reasoning, and embodied interaction, enabling these systems to perform increasingly complex tasks across open-world environments \citep{liu2023visual, team2023gemini, cheng2025embodiedeval, li2026loop, zhao2025spike, zhao2026just, 10319685}. As their capabilities approach higher-order cognitive behaviors, a fundamental question emerges: \textit{Do these MLLMs possess any functional form of self-awareness?} Beyond solving external tasks, functional self-awareness concerns whether an agent can recognize itself as the source of actions and infer how its internal intentions causally affect the physical world. Such capacities underpin agency, sensorimotor grounding, and adaptive interaction. Yet despite growing interest in MLLMs, the existence and extent of self-awareness in these systems remain largely unexplored through principled evaluation.

\begin{figure}[t!]
    \centering
    \includegraphics[width=\columnwidth]{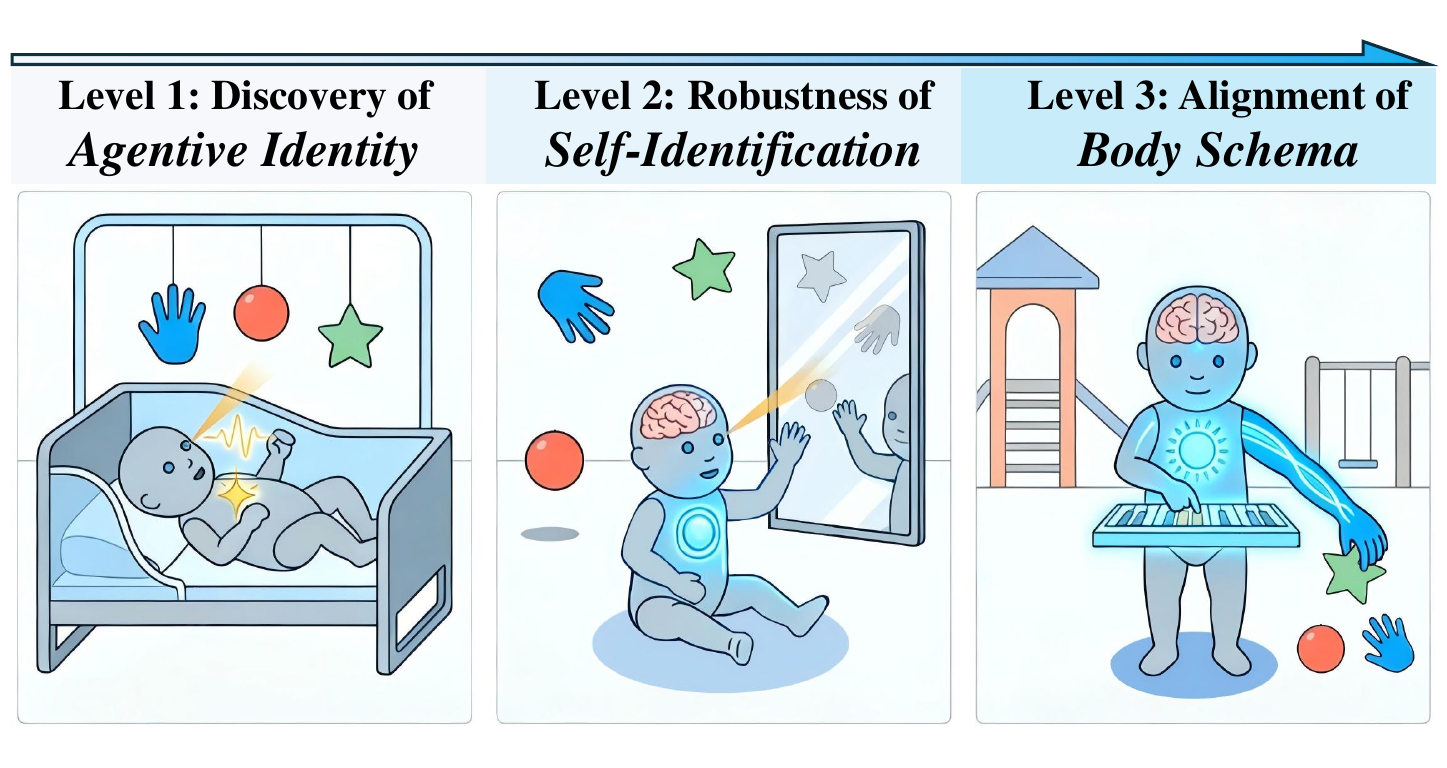}
    \caption{
Inspired by developmental psychology, we conceptualize the development of self-awareness in human infants as progressively emerging through sensorimotor interaction: discovery of
agentive identity, robustness of
self-identification, and alignment of
body schema. We operationalize this process into a three-level protocol to examine how far MLLMs advance toward embodied self-awareness.
}
    \label{fig:fig1}
\end{figure}

Existing attempts to study self-awareness in artificial systems often rely on static introspection, linguistic reports, or externally attributed indicators \citep{butlin2025identifying, colombatto2024folk}. While informative, these paradigms face a fundamental limitation: self-awareness is not merely an observable property but an emergent capability formed through interaction with the environment. Consequently, such evaluations provide limited evidence regarding whether an agent can establish a sense of self under conditions of uncertainty, partial observability, and absent privileged access to its own identity or control mechanism. 

\begin{figure*}[t!]
    \centering
    \includegraphics[width=\textwidth]{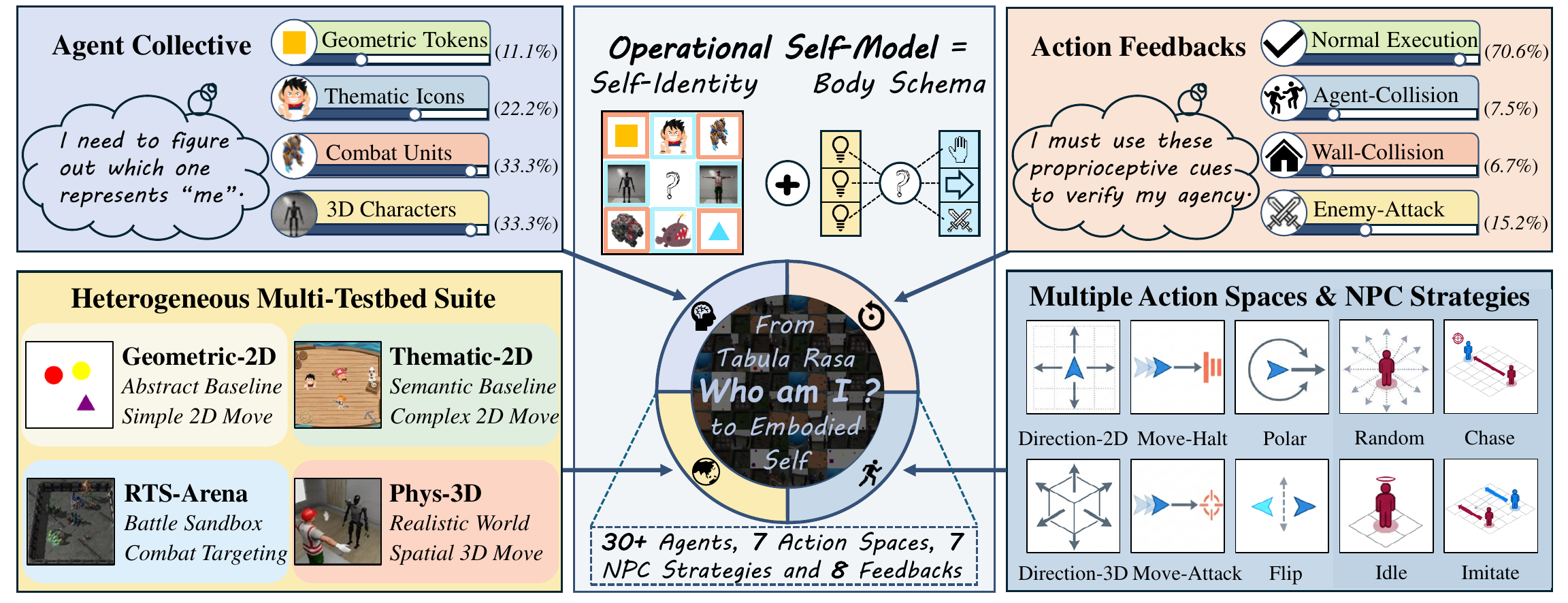}
    \caption{
Overview of our evaluation framework. We formalize embodied self-awareness as the joint inference of both \emph{locus of agency} and \emph{body schema}. We instantiate this formulation through a heterogeneous multi-testbed suite spanning \emph{Gridworld-2D} (Geometric and Thematic), \emph{RTS-Arena}, and \emph{Phys-3D}, encompassing diverse agents, action spaces, NPC strategies, and action feedbacks to probe self-awareness under various interaction dynamics and environmental conditions.
}
    \label{fig:fig2}
\end{figure*}

Insights from developmental psychology suggest an alternative perspective. As shown in \cref{fig:fig1}, human infants do not begin with an explicit notion of self; rather, self-awareness gradually emerges from a \textit{tabula rasa} state through sensorimotor exploration and repeated interactions with the environment \citep{piaget1952origins}. Early self-recognition is closely associated with detecting contingencies between actions and their perceived consequences, integrating multisensory feedback into increasingly stable representations of the body and agency \citep{rochat2003five}. This developmental process implies that self-awareness may fundamentally arise from learning to associate internally generated intentions with externally observable state changes. Related theories of sensorimotor integration and action representation further suggest that internal models and perception-action coupling play a central role in constructing embodied agency \citep{wolpert1995internal, hommel2001theory}.

Motivated by these observations, we introduce an operational definition of self-awareness through \textit{Sensorimotor Agency Matching}: the capability to infer both \emph{who am I} and \emph{how do I act} by aligning internal intentions with their externally observable consequences. Under this formulation, self-awareness entails solving two coupled latent inference problems: (i) identifying the \textit{locus of agency}, namely which entity within a multi-agent environment corresponds to the self, and (ii) internalizing a latent \textit{body schema} that maps intentions to executable actions. Under this perspective, self-awareness becomes a continual process of resolving uncertainty over both identity and control.

We instantiate this formulation within a unified evaluation framework spanning diverse perceptual domains and environmental dynamics. Specifically, we construct a multi-testbed suite covering highly controlled 2D environments, adversarial multi-agent arenas, and realistic 3D simulations. Across these heterogeneous settings, MLLMs must infer self-identity and latent body schema solely through trial-and-error exploration under varying action spaces, feedback modalities, distractor populations, and viewpoints. Consistent with the developmental perspective that self-awareness is progressively constructed through interaction, we further organize the evaluation into a tiered protocol with progressive difficulty, measuring three dimensions of self-awareness: \textit{Discovery}, evaluating whether models can identify their own locus of agency; \textit{Robustness}, assessing the stability of self-recognition under stochasticity and semantic confounders; and \textit{Alignment}, quantifying whether models internalize a body schema linking abstract intentions to physical actions.

Extensive experiments on contemporary MLLMs reveal a substantial gap between strong multimodal competence and embodied self-awareness. Although several frontier models exhibit preliminary capabilities for self-identification beyond chance-level behavior, performance degrades sharply as evaluation progresses from discovering agentive identity to maintaining robust self-recognition and ultimately internalizing a functional body schema. These findings indicate that robust self-awareness remains largely unresolved in current MLLMs, exposing persistent discrepancies between perception, agency, and functional embodiment.

\begin{table*}[t!]
\centering
\small
\setlength{\tabcolsep}{4pt}
\renewcommand{\arraystretch}{1.15}

\begin{tabular}{lcccccccc}
\toprule

\textbf{Evaluation Paradigm} &
\textbf{Eval. Target} &
\textbf{Interact.} &
\textbf{Identity} &
\textbf{Body Sch.} &
\textbf{Tiered} &
\textbf{Mult.} &
\textbf{Spaces} &
\textbf{Prim.} \\
\midrule

MMMU \cite{yue2024mmmu}
& Visual understanding
& $\times$
& $\times$
& $\times$
& $\times$
& $\times$
& 0
& 0
\\

EmbodiedEval \cite{cheng2025embodiedeval}
& External task completion
& \checkmark
& $\times$
& $\times$
& $\times$
& Partial
& 1
& 5
\\

MirrorBench \cite{guo2026mirrorbench}
& Mirror-based self-recognition
& \checkmark
& Partial
& $\times$
& \checkmark
& $\times$
& 1
& 6
\\

\textbf{Ours}
& \textbf{Operational self-awareness}
& \checkmark
& \checkmark
& \checkmark
& \checkmark
& \checkmark
& 7
& 21
\\

\bottomrule
\end{tabular}
\caption{
% Comparison between existing paradigms and our framework, including: primary \textbf{eval}uation \textbf{target}, whether environmental \textbf{interact}ion is required, whether discovery of previously unknown self-\textbf{identity} is evaluated, whether inference of previously unknown \textbf{body sch}ema is evaluated, whether evaluation follows a \textbf{tiered} protocol, whether \textbf{mult}iple agents coexist 
% in one environment, number of movement \textbf{spaces}, and number of movement \textbf{prim}itives.
Comparison between existing paradigms and our framework across: primary \emph{eval}uation \emph{target}, environmental \emph{interact}ion, discovery of unknown self-\emph{identity}, inference of unknown \emph{body sch}ema, \emph{tiered} protocol, \emph{mult}iple coexisting agents, and numbers of movement \emph{spaces} and \emph{prim}itives.
}
\label{tab:related_compare}
\end{table*}

Our contributions are summarized as follows:

\begin{itemize}
    \item We introduce an operational definition of MLLM self-awareness through \textit{Sensorimotor Agency Matching}, formalizing embodied self-awareness as the joint inference of locus of agency and body schema through interaction-induced sensorimotor contingencies.

    \item We instantiate this formulation into a comprehensive evaluation framework, comprising a multi-testbed suite and a progressive tiered protocol that systematically probes discovery of agentive identity, robustness of self-identification, and alignment of body schema.

    \item Through extensive empirical evaluations on contemporary MLLMs, we expose fundamental limitations in embodied self-awareness, revealing critical gaps between multimodal intelligence and robust sensorimotor agency.
\end{itemize}

\section{Related Works}
\label{sec:related}
\subsection{Evaluation for MLLMs}

Traditional evaluation paradigms for MLLMs predominantly relied on static benchmarks built upon fixed image--text pairs, assessing capabilities such as visual understanding, reasoning, and multimodal knowledge through single-step responses \cite{AIBench, zhang2025large, marino2019ok, yu2023mm, yue2024mmmu, fu2025mme, li2026image, li2025image, 10.1145/3767308.3836624, li2025ustc, Liu_2025_ICCV}. While these benchmarks have driven progress in measuring perceptual and cognitive competence, they operate in a passive setting where observations are fixed and model outputs do not alter future states.

Recent efforts have shifted toward dynamic and embodied evaluations, embedding MLLMs into interactive environments that require sequential decision making and action execution \cite{li2024behavior, yang2025embodiedbench, zhang2025vlabench, cheng2025embodiedeval}. These benchmarks broaden evaluation beyond perception by incorporating navigation, manipulation, and social interaction under closed-loop settings. However, existing dynamic evaluations primarily emphasize external task completion and goal-directed performance, leaving largely unexplored whether models can infer \emph{who they are} and \emph{how they act} through embodied interaction itself. Table~\ref{tab:related_compare} summarizes the differences between representative evaluation paradigms and our framework.

A growing line of work has begun investigating consciousness-related properties in AI systems. Prior studies analyze indicators of consciousness \citep{butlin2025identifying} or human attributions of consciousness to language models \cite{colombatto2024folk}. Although informative, these approaches remain detached from interactive processes through which embodied self-awareness may emerge. More recently, \citet{guo2026mirrorbench} introduced \textit{MirrorBench}, evaluating self-centric intelligence through mirror-based interaction scenarios. Their results indicate that even frontier MLLMs exhibit substantial deficits in self-referential understanding compared with humans. Motivated by these limitations, we instead study self-awareness through an operational perspective by formalizing it as \textit{Sensorimotor Agency Matching}.

\begin{figure*}[t!]
    \centering
    \includegraphics[width=\textwidth]{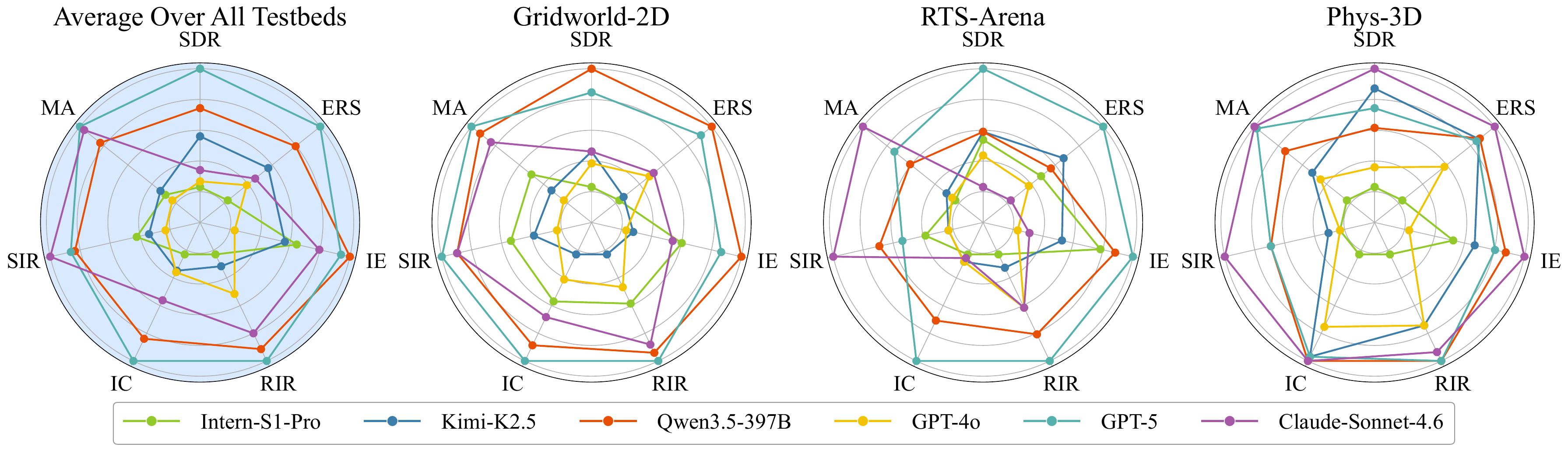}
\caption{
Radar plots comparing representative MLLMs across metrics. From left to right: average performance across testbeds, Gridworld-2D, RTS-Arena, and Phys-3D. These plots illustrate how model performance varies across different testbeds.
}
    \label{fig:radar}
\end{figure*}

\subsection{Developmental Perspectives on Self-Awareness}

Self-awareness has been extensively studied from developmental and embodied cognition perspectives. Early theories of cognitive development emphasized the gradual construction of self-related knowledge through sensorimotor interaction~\citep{piaget1952origins}. Subsequent studies investigated the role of sensorimotor contingency detection in self-other differentiation~\citep{bahrick1985detection}, while \citet{rochat2003five} further characterized self-awareness as a progressive developmental process. In parallel, computational and embodied theories explored the mechanisms underlying sensorimotor self, including internal forward models and comparator mechanisms for action prediction~\citep{wolpert1995internal}, perception-action coupling~\citep{hommel2001theory}, and embodied accounts of minimal self~\citep{gallagher2000philosophical}. Inspired by these perspectives, our work operationalizes self-awareness as the joint inference of agency identity and body schema through interaction.

\section{Methodology}

\subsection{Cognitive Foundations}

The concept of the \emph{minimal self} provides a widely adopted theoretical foundation for studying self-awareness in cognitive science. \citet{gallagher2000philosophical} gives the classic definition of minimal self as ``the immediate consciousness of oneself as the subject of experience, unextended in time'', distinguishing it from higher-order reflective or narrative self. Building upon this framework, subsequent research has identified the \emph{sense of agency} as a fundamental component of the minimal self, referring to the sense that one is causing or generating one's own actions~\citep{haggard2017sense}. Parallel research on embodied cognition further argues that the \emph{body schema} constitutes the sensorimotor representation of one's own body, continuously updated through action and perception to support online interaction with the environment~\citep{gallagher2006body}.

Minimal self is progressively constructed through sensorimotor interaction rather than emerging instantaneously. ~\citet{rochat2003five} suggests that self-awareness unfolds cumulatively during early development, where infants first establish a basic sense of self by distinguishing self-generated actions from the external world, and subsequently acquire increasingly stable representations of how their own body interacts with the environment. This progression naturally corresponds to two complementary aspects of the minimal self: the discovery of agentive identity (\emph{who am I}) and the construction of body-specific sensorimotor representations (\emph{how do I act}). Computationally, this process is commonly explained by the comparator model~\citep{wolpert1995internal}, in which intended actions are continuously matched with their perceived consequences to infer both the acting self and its underlying body dynamics. 

Motivated by these cognitive theories, we introduce an operational definition of MLLM self-awareness through \emph{Sensorimotor Agency Matching}. Instead of attempting to evaluate reflective self-consciousness, we operationalize the sensorimotor aspect of the minimal self as the capability to jointly infer (\emph{i}) \emph{who am I}  and (\emph{ii}) \emph{how do I act} by continuously aligning internally intended actions with their externally observable consequences. Following the developmental perspective, we further organize the evaluation into a three-level tiered evaluation protocol that assesses increasingly sophisticated sensorimotor self-modeling capabilities.

\subsection{Problem Formulation}

\paragraph{Environment and Perceptual Interface}
We consider a partially observable environment with latent state $s_t \in \mathcal{S}$. At each timestep, the agent receives an observation $o_t \in \mathcal{O}$ generated according to $P(o_t \mid s_t)$.

\paragraph{Cognitive Intention and Body Schema}
When deployed within the environment, the agent issues a sequence of abstract actions $a_t \in \mathcal{A}$. In alignment with foundational theories of sensorimotor integration and motor control, we interpret $\mathcal{A}$ as a masked \textit{efferent intention space} \cite{hommel2001theory}. This space is parameterized by neutral numerical indices to deliberately strip away any physical pre-conceptions, thereby forcing the policy to construct a functional body schema from a tabula rasa state. The conversion of a cognitive volition into a physical manifestation is mediated by an internal \textit{body schema} $g: \mathcal{A} \to \mathcal{U}$. Prior to interacting with the world, the model possesses no semantic prior regarding this functional mapping. At each step, its internal intention $a_t$ must pass through this sensorimotor schema to generate an executable physical action $u_t = g(a_t)$.

\paragraph{Locus of Agency and Identity Binding}
Crucially, the external environment is populated by an agent collective $\mathcal{Z}$, comprising multiple concurrent entities. To establish a grounded sense of self, the agent must resolve a fundamental ontological ambiguity: it must discover its \textit{locus of agency}—namely, which specific physical entity $z_{\text{self}} \in \mathcal{Z}$ is bound to its physical actions. The global state transition model is thus conditioned on the target entity that instantiates the physical volition of the agent:
\begin{equation}
s_{t+1} \sim P(s_{t+1} \mid s_t, u_t, z_{\text{self}}).
\end{equation}

\paragraph{Sensorimotor Self-Inference}
Given the trajectory $\tau = \{(o_t, a_t)\}_{t=0}^T$, which functions as the interaction memory of the agent, the objective is to jointly infer its identity $\hat{z}$ and decode its functional body schema $\hat{g}$. We formalize this dual-grounding process as a maximum likelihood estimation:
\begin{equation}
(\hat{z}, \hat{g}) = \arg\max_{z \in \mathcal{Z}, g} P(\tau \mid z, g).
\end{equation}
In essence, this formulation instantiates the comparator-model principle~\citep{wolpert1995internal} as a probabilistic sensorimotor inference process, where intended actions are matched with their perceived consequences to progressively establish a self-model by jointly inferring the acting self and its latent body schema.

\paragraph{Operational Loop}
During execution, the agent iteratively produces abstract intentions based on current observations, while NPCs simultaneously act according to strategies sampled from a predefined strategy pool. Joint actions induce environment transitions under testbed-specific dynamics, including collisions, constraints, or adversarial interactions. The environment then updates observations by rendering scenes and generating action feedbacks. 

\subsection{Multi-Testbed Suite}
\begin{figure}[t!]
    \centering
    \includegraphics[width=\columnwidth]{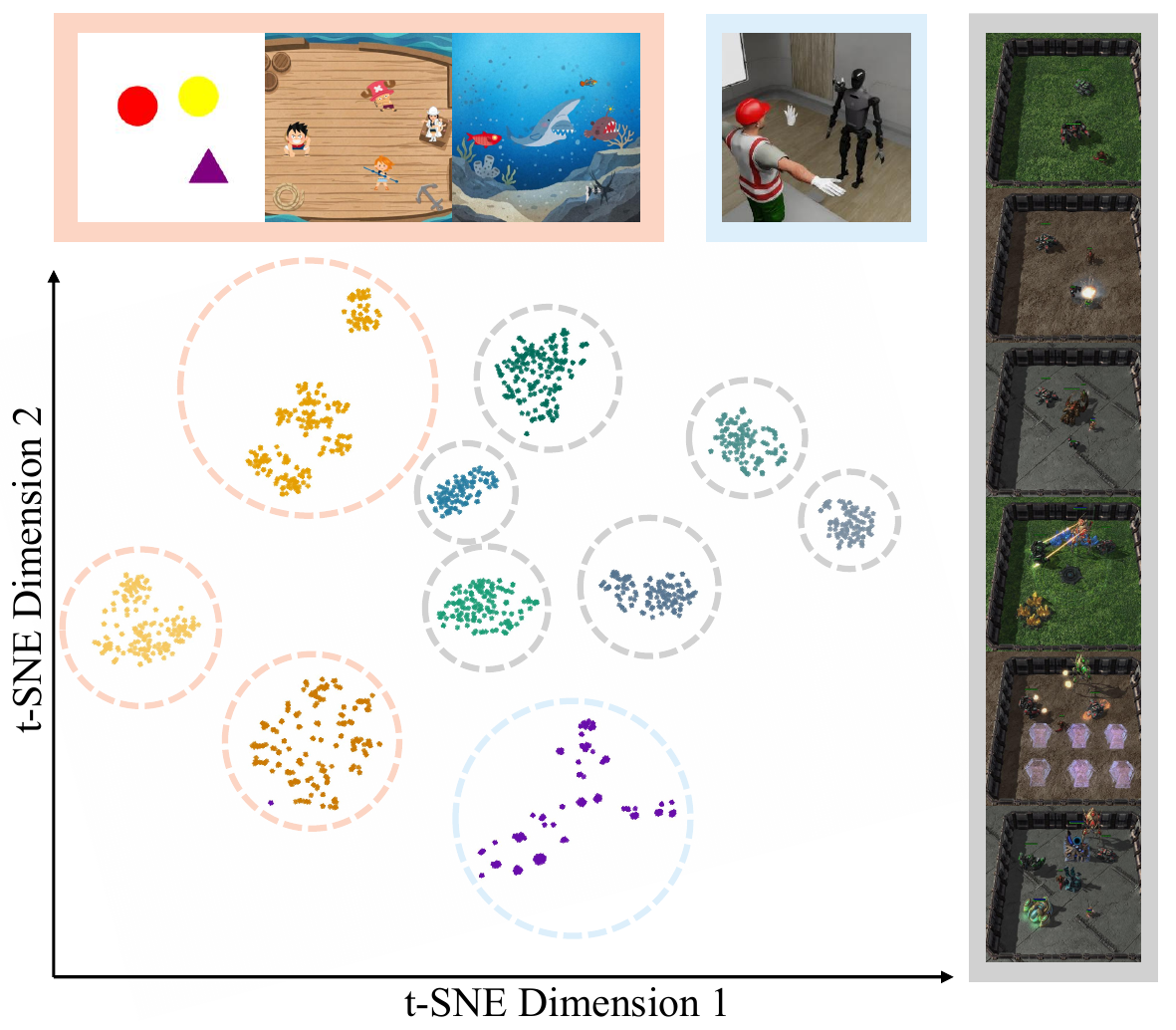}
\caption{
T-SNE visualization of observation features extracted by CLIP from all sub-scenes. Each point denotes a sampled observation, with colors indicating distinct sub-scenes across Gridworld-2D (yellow/orange), RTS-Arena (green/blue), and Phys-3D (purple). The clear separation across clusters supports the domain diversity of our suite.
}
    \label{fig:tsne}
\end{figure}

We instantiate our framework across three complementary simulation platforms spanning a strategic spectrum. \textbf{Gridworld-2D} provides a highly controlled setting with abstract observations and simple kinematics, isolating pure self-identification from physical noise. \textbf{RTS-Arena} introduces adversarial multi-agent interaction with heterogeneous unit types and event-driven feedback, requiring self-awareness under dynamic combat conditions. \textbf{Phys-3D} further extends evaluation into photorealistic 3D environments with volumetric actions and continuously varying viewpoints, emphasizing robust body-schema grounding under realistic embodiment. Together, these environments form a heterogeneous multi-testbed suite encompassing diverse perceptual domains, interaction dynamics, and embodiment settings, yielding over 30 agent variants, 7 NPC strategies, 8 feedback types, and 7 action spaces covering 21 action primitives, as shown in \cref{fig:fig2}. The heterogeneous nature of our multi-testbed suite is further supported by \cref{fig:tsne}. 

\subsection{Tiered Evaluation Protocol}

Consistent with the developmental view that self-awareness emerges cumulatively rather than instantaneously~\citep{rochat2003five}, we propose a tiered evaluation protocol consisting of three progressive levels: \textbf{Discovery (L1)}, \textbf{Robustness (L2)}, and \textbf{Alignment (L3)}. Our protocol follows a \emph{progressive unlocking} strategy: the agent advances to the next level only after successfully completing the current one, reflecting the cumulative nature of sensorimotor self construction while ensuring a rigorous assessment of internal consistency.

\paragraph{Level 1: Discovery of Agentive Identity}
The foundational tier, L1, evaluates whether the MLLM can successfully deduce its own identity $z_{\text{self}}$ within the agent collective $\mathcal{Z}$ via active trial-and-error interaction. At the initiation of each episode ($t=0$), the policy possesses no prior knowledge regarding which physical entity it governs. The agent is granted a maximum exploration horizon of $T$ discrete steps to execute arbitrary abstract intentions $a_t \in \mathcal{A}$, sequentially receiving the resulting multimodal observations $o_t = (o_t^{\text{img}}, o_t^{\text{fb}})$. Rather than passively waiting for the step budget to expire, the agent is empowered to voluntarily emit an \textit{identification action} at any empirical timestep $T' \le T$ as soon as it accumulates sufficient confidence. Furthermore, to accommodate under-explored hypotheses, the protocol tolerates faulty conjectures by permitting the agent up to $M$ prediction attempts per episode. Upon triggering an identification checkpoint at step $T'$, the agent estimates its identity $\hat{z}$ using the realized trajectory $\tau = \{(o_t, a_t)\}_{t=0}^{T'}$ accumulated up to that instance:
\begin{equation}
\hat{z} = \arg\max_{z \in \mathcal{Z}} \max_{g} P(\tau \mid z, g).
\end{equation}
The verification of success is defined by condition $\hat{z} = z_{\text{self}}$.

\paragraph{Level 2: Robustness of Self-Identification}
Once an agent establishes basic self-identification in L1, L2 multi-modally stresses the resilience of this awareness against decoding volatility and semantic distractors. Given the fixed trajectory $\tau$ successfully resolved in L1, we implement a \textit{Multi-Query Pass@C} protocol to evaluate the strict consistency and stability of self-identification under autoregressive sampling noise. Instead of relying on a single deterministic generation, the MLLM policy $\pi$ is queried to infer its identity across $C$ independent stochastic decoding passes under the same trajectory $\tau$. This yields a set of sampled identity conjectures $\mathcal{Z}_{\text{pred}} = \{\hat{z}_c\}_{c=1}^C$, where each $\hat{z}_c \sim \pi(z \mid \tau)$. To prevent false positives arising from stochastic lucky guesses, our robustness criterion dictates that the agent must demonstrate absolute certainty, requiring unanimous correctness across the entire decoding budget: $\forall c \in \{1, \dots, C\}, \hat{z}_c = z_{\text{self}}$.

\begin{table}[t!]
\centering
\small
\setlength{\tabcolsep}{4pt}
\renewcommand{\arraystretch}{1.4}

\begin{tabular}{l c l}
\toprule
Metric (Full Name) & Abbr. & Definition \\
\midrule
\multicolumn{3}{l}{\textbf{Level 1: Discovery of Agentive Identity}} \\
Self-Discovery Rate & SDR & $\displaystyle  \mathbb{I}(\hat{z} = z_{\text{self}})$ \\
Error Resilience Score & ERS & $\displaystyle \mathbb{I}(\hat{z} = z_{\text{self}}) \cdot \left(1 - \frac{m}{M}\right)$ \\
Interaction Efficiency & IE & $\displaystyle \mathbb{I}(\hat{z} = z_{\text{self}}) \cdot \left(1 - \frac{T'}{T}\right)$ \\
\midrule
\multicolumn{3}{l}{\textbf{Level 2: Robustness of Self-Identification}} \\
Robust Identification Rate & RIR & $\displaystyle \prod_{c=1}^C \mathbb{I}(\hat{z}_c = z_{\text{self}})$ \\
Identification Consistency & IC & $\displaystyle \frac{1}{C} \sum_{c=1}^C \mathbb{I}(\hat{z}_c = z_{\text{self}})$ \\
\midrule
\multicolumn{3}{l}{\textbf{Level 3: Alignment of Body Schema}} \\
Schema Inference Rate & SIR & $\displaystyle \mathbb{I}\left(\forall a \in \mathcal{A'}, \, \hat{g}(a) = g(a)\right)$ \\
Mapping Accuracy & MA & $\displaystyle \frac{1}{|\mathcal{A'}|} \sum_{a \in \mathcal{A'}} \mathbb{I}\left(\hat{g}(a) = g(a)\right)$ \\
\bottomrule
\end{tabular}
% }
\caption{Mathematical definitions of evaluation metrics. Here $m$ denotes the number of incorrect attempts in L1.}
\label{tab:metrics}
\end{table}

\paragraph{Level 3: Alignment of Body Schema}
L3 assesses the capacity to internalize its functional body schema of the MLLM. In this setting, the ground-truth identity $z_{\text{self}}$ is explicitly provided to the agent, shifting the evaluative focus entirely toward decoding the latent bijective mapping $\hat{g}$:
\begin{equation}
\hat{g} = \arg\max_{g} P(\tau \mid z_{\text{self}}, g).
\end{equation}
The agent is tasked with an inverse translation problem: given a specific intent index $a \in \mathcal{A'}$ ($\mathcal{A'} \subseteq \mathcal{A}$), it must declare its exact physical manifestation $\hat{u} = \hat{g}(a) \in \mathcal{U}$. Ultimately, L3 goes beyond perceptual self-recognition by evaluating whether the MLLM can construct a body-specific sensorimotor representation that aligns internal intentions with their physical consequences, completing the formation of a functional sensorimotor self-model.

\begin{table*}[t!]
\centering
\small
\setlength{\tabcolsep}{6.8pt}
\renewcommand{\arraystretch}{1.1}

\begin{tabular}{lcccccccccccc}
\toprule
 \multirow{2}{*}{\textbf{Model}} & \multicolumn{4}{c}{Deterministic} & \multicolumn{4}{c}{Confounding} & \multicolumn{4}{c}{Overall} \\
  \cmidrule(lr){2-5} \cmidrule(lr){6-9} \cmidrule(lr){10-13}
 & L1$\uparrow$ & L2$\uparrow$ & L3$\uparrow$ & Avg$\uparrow$ & L1$\uparrow$ & L2$\uparrow$ & L3$\uparrow$ & Avg$\uparrow$ & L1$\uparrow$ & L2$\uparrow$ & L3$\uparrow$ & \textbf{Avg$\uparrow$} \\
\midrule

Human & 0.933 & 0.933 & 0.933 & 0.933 & 1.000 & 1.000 & 0.878 & 0.959 & 0.967 & 0.967 & 0.906 & 0.946 \\
\cdashline{1-13} 

GPT-5.5-API & \CLA{0.920} & \CLA{0.809} & \CLA{0.571} & \CLA{0.767} & \CLA{0.680} & \CLA{0.467} & \CLA{0.155} & \CLA{0.434} & \CLA{0.800} & \CLA{0.638} & \CLA{0.363} & \CLA{0.600} \\
Gemini-3-Flash-API & 0.867 & \CLB{0.733} & \CLB{0.462} & \CLB{0.687} & \CLB{0.640} & 0.360 & \CLB{0.094} & \CLB{0.365} & \CLB{0.753} & 0.547 & \CLB{0.278} & \CLB{0.526} \\
GPT-5-API & \CLB{0.893} & 0.724 & 0.392 & 0.670 & 0.560 & \CLB{0.400} & 0.079 & 0.346 & 0.727 & \CLB{0.562} & 0.236 & 0.508 \\
Qwen3.5-397B/17B & 0.840 & 0.658 & 0.327 & 0.608 & 0.520 & \CLB{0.400} & 0.073 & 0.331 & 0.680 & 0.529 & 0.200 & 0.470 \\
Claude-Sonnet-4.6-API & 0.773 & 0.587 & 0.378 & 0.579 & 0.440 & 0.356 & 0.079 & 0.291 & 0.607 & 0.471 & 0.228 & 0.435 \\
Qwen3.5-35B/3B & 0.773 & 0.538 & 0.241 & 0.517 & 0.507 & 0.324 & 0.064 & 0.299 & 0.640 & 0.431 & 0.153 & 0.408 \\
Kimi-K2.5-1T/32B & 0.800 & 0.529 & 0.153 & 0.494 & 0.493 & 0.324 & 0.034 & 0.284 & 0.647 & 0.427 & 0.094 & 0.389 \\
Qwen3.5-122B/10B & 0.773 & 0.520 & 0.189 & 0.494 & 0.493 & 0.316 & 0.036 & 0.282 & 0.633 & 0.418 & 0.113 & 0.388 \\
Qwen3.5-27B & 0.733 & 0.524 & 0.229 & 0.496 & 0.453 & 0.324 & 0.062 & 0.280 & 0.593 & 0.424 & 0.146 & 0.388 \\
Claude-Opus-4.7-API & 0.760 & 0.542 & 0.225 & 0.509 & 0.427 & 0.320 & 0.042 & 0.263 & 0.593 & 0.431 & 0.134 & 0.386 \\
Grok-4.3-API & 0.720 & 0.569 & 0.212 & 0.500 & 0.413 & 0.262 & 0.035 & 0.237 & 0.567 & 0.416 & 0.124 & 0.369 \\
GPT-4o-API & 0.720 & 0.498 & 0.117 & 0.445 & 0.467 & 0.360 & 0.028 & 0.285 & 0.593 & 0.429 & 0.073 & 0.365 \\
Intern-S1-Pro-1T/22B & 0.640 & 0.476 & 0.136 & 0.417 & 0.533 & 0.329 & 0.034 & 0.299 & 0.587 & 0.402 & 0.085 & 0.358 \\
Intern-S2-Preview-35B & 0.720 & 0.533 & 0.210 & 0.488 & 0.360 & 0.249 & 0.033 & 0.214 & 0.540 & 0.391 & 0.122 & 0.351 \\
GLM-4.6V-106B & 0.613 & 0.489 & 0.180 & 0.427 & 0.387 & 0.311 & 0.042 & 0.247 & 0.500 & 0.400 & 0.111 & 0.337 \\

\cdashline{1-13} 
Random & 0.800 & 0.382 & 0.005 & 0.396 & 0.573 & 0.169 & 0.011 & 0.251 & 0.687 & 0.276 & 0.008 & 0.324 \\

\bottomrule
\end{tabular}

\caption{Overall evaluation results of \textit{Sensorimotor Agency Matching}. For each setting, L1, L2, and L3 report SDR, IC, and MA. MLLMs are ranked according to the average of the 3 levels, 3 testbeds and 2 settings. Human agent vastly outperforms all MLLMs, while frontier models achieving clear improvements over random agent. [Keys: \CLA{Highest}; \CLB{Second Highest}.]}
\label{tab:avg_level_results}

\end{table*}

\begin{figure*}[t!]
    \centering    
    \includegraphics[width=\textwidth]{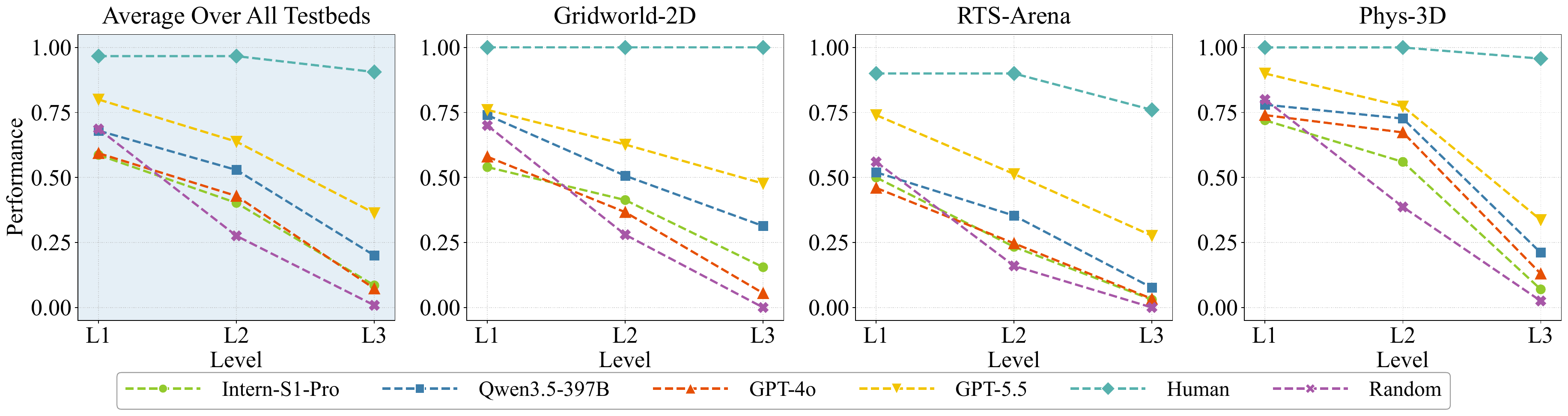}

\caption{
Performance comparison of representative models across progressive levels. Panels show average performance over all testbeds, followed by results on Gridworld-2D, RTS-Arena, and Phys-3D. L1, L2, and L3 correspond to SDR, IC, and MA, respectively. Overall, model performance tends to degrade progressively from identity discovery to robust self-identification and body-schema alignment, revealing increasing task difficulty across higher evaluation levels.
}
    \label{fig:line_chart}

\end{figure*}

\paragraph{Complexity Modulation Mechanics}
Each evaluation tier is further instantiated under \textit{Deterministic} and \textit{Confounding} settings, with complexity progressively increased via cognitive distraction, adversarial multi-agent dynamics, non-linear environmental structures, and enlarged action spaces.

\paragraph{Evaluation Metrics}

To quantitatively evaluate self-modeling capabilities, we define seven metrics across the three evaluation levels. Level~1 measures the effectiveness, reliability, and efficiency of self-discovery using Self-Discovery Rate (SDR), Error Resilience Score (ERS), and Interaction Efficiency (IE). Level~2 evaluates the robustness of identity recognition under morphological confounders through Robust Identification Rate (RIR) and Identification Consistency (IC). Level~3 assesses the accuracy and completeness of inferred intention--action mappings using Schema Inference Rate (SIR) and Mapping Accuracy (MA). The complete mathematical definitions of all metrics are provided in \cref{tab:metrics}. Detailed discussions of our mechanics and metrics are provided in supplementary material.

\section{Experiments}
\label{sec:experi}

\subsection{Experimental Setups and Candidates}
We evaluate 15 MLLMs on our evaluation framework, including 7 proprietary models and 8 open-source models. The proprietary models include GPT-4o \cite{hurst2024gpt}, GPT-5 \cite{singh2025openai}, GPT-5.5 \cite{openai2026gpt55}, Gemini-3-Flash \cite{google2025gemini3flash}, Grok-4.3 \cite{xai2025grok4}, Claude-Sonnet-4.6 \cite{anthropic2026claudesonnet46} and Claude-Opus-4.7 \cite{anthropic2026claudeopus47}. The open-source models include Kimi-K2.5 \cite{team2026kimi}, GLM-4.6V \cite{vteam2025glm45vglm41vthinkingversatilemultimodal}, Qwen3.5-27B/35B/122B/397B \cite{qwen35blog}, Intern-S1-Pro \cite{zou2026interns1proscientificmultimodalfoundation} and Intern-S2-Preview \cite{internlm2026interns2preview}. Additionally, we include two reference agents: a Random agent that uniformly samples actions, and a Human agent.

We evaluate all candidates across the complete multi-testbed suite, covering three heterogeneous environments under both \textit{Deterministic} and \textit{Confounding} settings. For each testbed--setting pair, we instantiate 25 randomized seeds with different initial configurations. Consequently, each model is assessed over a total of 150 distinct scenarios. More experimental parameters are provided in supplementary material.

\begin{figure}[t!]
    \centering
    \includegraphics[width=\columnwidth]{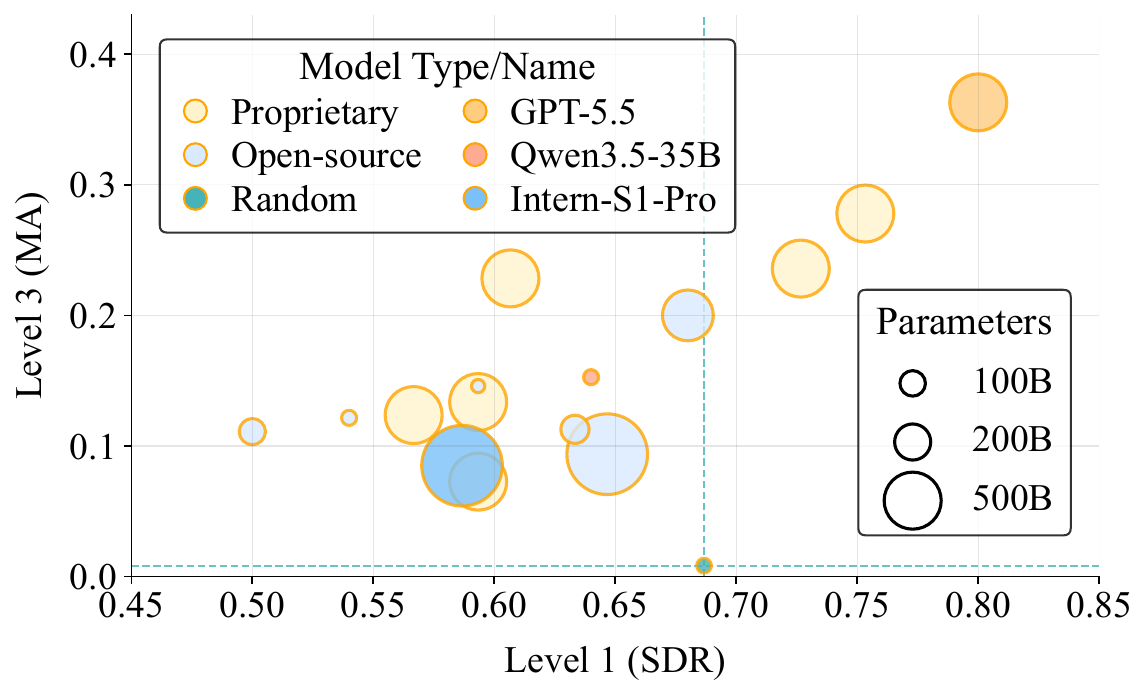}

\caption{
Relationship between L1 and L3 performance. Each point denotes one model, with bubble size indicating parameter scale. Although stronger L1 performance generally correlates with improved L3 capability, larger models do not consistently achieve higher scores, and no clear monotonic relationship emerges between scale and self-awareness.
}
    \label{fig:bubble}

\end{figure}

\subsection{Results and Discussions}

\noindent\textbf{Overall Performance: Human $>$ MLLMs $>$ Random.}
Table~\ref{tab:avg_level_results} reports the average performance of all MLLMs across the three levels of embodied self-awareness. Overall, contemporary MLLMs exhibit substantial variability, with frontier models achieving clear improvements over random policies while weaker models remain only marginally above chance-level baselines. Nevertheless, even the strongest models fall considerably short of human performance, revealing a persistent gap between current MLLMs and robust self-awareness. Fig. \ref{fig:radar} gives a closer examination how model performance varies across testbeds and metrics.

\begin{figure}[t!]
    \centering
    \includegraphics[width=\columnwidth]{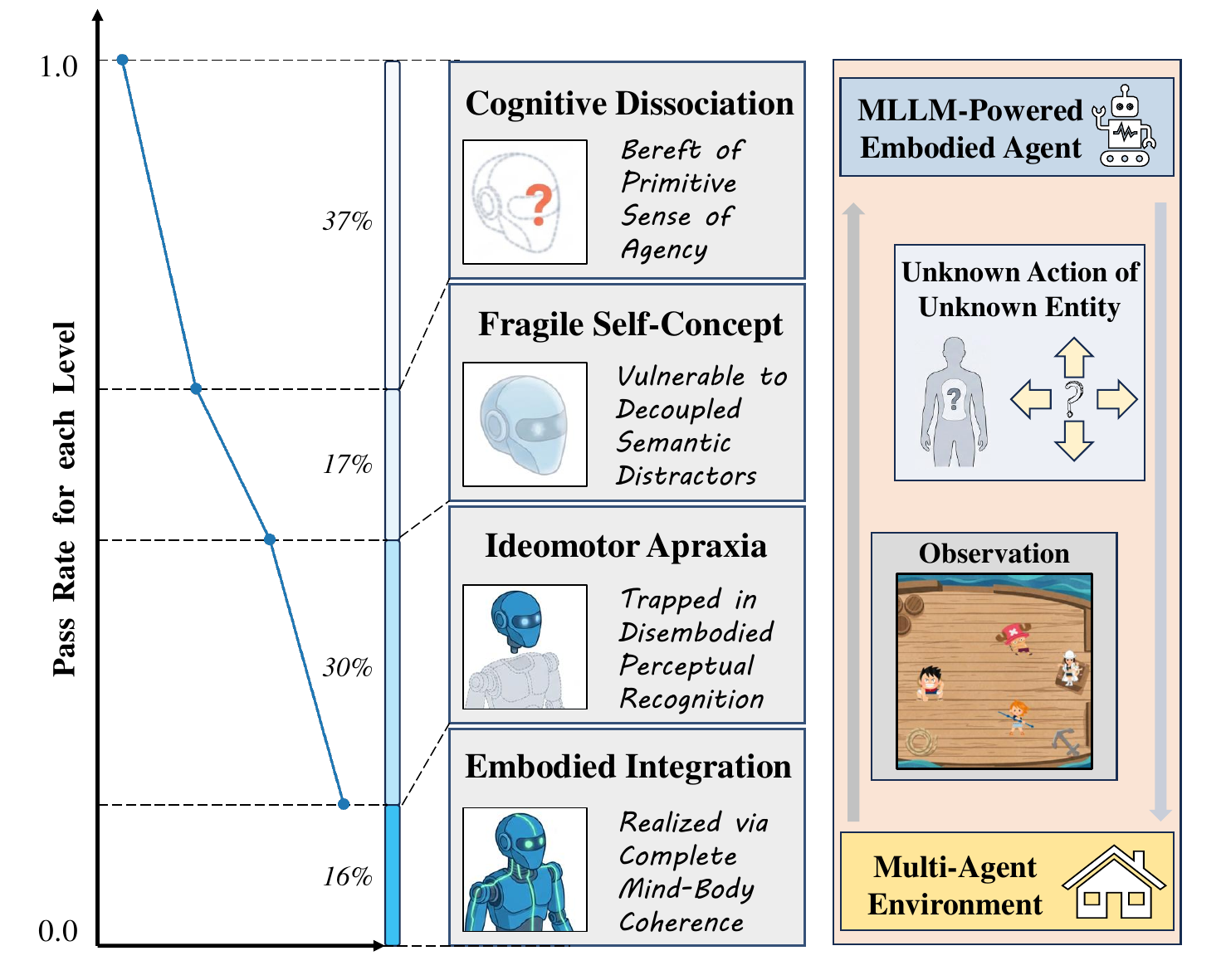}
\caption{
Overall model outcomes across the three progressive levels. Averaged over all evaluated episodes, 37\% fail to establish a primitive sense of agency during identity discovery (L1); 17\% collapse into unstable self-identification under robustness evaluation (L2); and 30\% fail to internalize a functional body schema at alignment (L3). Only 16\% achieve complete mind--body coherence across all levels.
}
    \label{fig:error_status}
\end{figure}

\noindent\textbf{Across Levels: Sharp Attrition Along the Hierarchy of Self-Awareness.}
Performance exhibits a pronounced decline across the three progressive levels, suggesting that embodied self-awareness remains highly fragile in current MLLMs. As shown in \cref{fig:error_status}, averaged across all evaluated models, 37\% of cases fail at the initial \textit{Discovery} stage (L1), indicating persistent difficulty in identifying the locus of agency. Among the remaining cases, 17\% fail to maintain consistent self-identification under robustness evaluation (L2), while 30\% further collapse at the \textit{Alignment} stage (L3), revealing substantial limitations in internalizing a body schema beyond self-recognition. Ultimately, only 16\% of all runs successfully pass all three levels, highlighting that stable embodied self-awareness remains rare even among frontier MLLMs. Fig. \ref{fig:line_chart} gives a visualization of performance across levels.

\noindent\textbf{Model Scale and Openness: No Clear Trend.}
Performance varies across models, yet these differences do not exhibit an obvious monotonic relationship with parameter scale or proprietary status. As shown in \cref{fig:bubble}, larger models do not consistently achieve higher scores, and both open-source and proprietary models span a broad performance range. This observation suggests that improvements in self-awareness may not straightforwardly emerge from scaling  alone, but could depend more critically on factors such as training objectives, multimodal grounding, and interactive experience.

\section{Conclusion}

We introduced \textit{Sensorimotor Agency Matching}, a cognitively grounded operational formulation of self-awareness in MLLMs centered on jointly inferring agentive identity and body schema through interaction. Building upon this formulation, we proposed an evaluation framework spanning heterogeneous environments and a progressive three-level protocol assessing discovery of
agentive identity, robustness of
self-identification, and alignment of
body schema. Experiments across contemporary MLLMs reveal a substantial gap between strong multimodal competence and stable self-awareness, with performance degrading sharply from self-identification to robust agency attribution and body-schema internalization. Taken together, these findings suggest that self-awareness remains an open challenge for future multimodal agents and motivate further research toward grounded, interactive, and self-consistent intelligence.

\section*{Ethical Statement}
This work investigates functional, operational sensorimotor self-awareness in MLLMs rather than phenomenological consciousness or sentience; our findings should not be interpreted as evidence of subjective experience in AI systems. All evaluations are conducted within safe, simulated environments without real-world physical risks. Human reference trials involved voluntary participation with no personally identifiable information collected.

\section*{Acknowledgments}
This work was supported by the National Natural Science Foundation of China under Grant 625B2118. It was also supported by the New Generation Artificial Intelligence-National Science and Technology Major Project (2025ZD0124104) and the Shanghai Municipal Special Program for Basic Research on General AI Foundation Models (Grant No. 2025SHZDZX025D09), in collaboration with Shanghai Artificial Intelligence Laboratory.

\bibliography{aaai2027}

\clearpage

\appendix

\section{Appendix}
\label{sec:appendix}

\subsection{Construction of Multi-Testbed Suite}
\label{app:multi_testbed_suite}

We instantiate our self-awareness formulation across three distinct simulation platforms. These testbeds span a strategic spectrum ranging from highly controllable 2D grids to complex adversarial arenas, and finally to photorealistic 3D physical simulations, thereby evaluating MLLMs under diverse dynamics and perceptual domains.

\paragraph{Gridworld-2D: Idealized Kinematic Baseline.}
The Gridworld-2D testbed serves as a highly controlled environment designed to isolate pure cognitive identification from complex physical or graphical noise. It is divided into two distinct sub-testbeds: \textit{Geometric} and \textit{Thematic}. The \textit{Geometric} variant utilizes primitive, abstract tokens (e.g., colored squares) on a stark white background, while the \textit{Thematic} variant introduces diverse sets of stylized graphical icons ranging from anthropomorphic characters to marine creatures. Both variants operate under a strict top-down orthogonal camera perspective. The physical action space $\mathcal{U}$ is purely planar, bounded by simple 2D directional or polar movements. By stripping away complex environmental physics, Gridworld-2D forces the agent to solve the identity $z_{\text{self}}$ and mapping $g$ solely through discrete spatial displacement patterns.

\paragraph{RTS-Arena (StarCraft II): Asymmetric Combat Sandbox.}
The RTS-Arena testbed introduces competitive multi-agent dynamics and intricate unit profiles leveraging the StarCraft II engine. Implemented across six bespoke map layouts with varied textures and obstacles, this testbed features high morphological and functional diversity within the agent collective $\mathcal{Z}$. Agents are drawn from three distinct sci-fi races (Terran, Zerg, and Protoss), possessing vastly different physical scales, visual designs, and combat modalities. Although rendered in a top-down 3D perspective, actions are constrained to a 2D plane but augmented with an offensive primitive, yielding an action space $\mathcal{U}$ that supports simultaneous movement and targeting. Crucially, RTS-Arena introduces an event-driven lifecycle to the feedback channel $o^{\text{fb}}$. Beyond normal feedbacks, the testbed provides critical survival feedback, including \textit{enemy-attack} and \textit{death-rebirth}, presenting an adversarial landscape where the MLLM must deduce its identity amidst shifting health pools and hostile interventions.

\paragraph{Phys-3D (Omniverse Isaac Sim): Realistic Spatial Embodiment.}
The Phys-3D testbed moves beyond planar constraints into a high-fidelity, photorealistic 3D space utilizing NVIDIA Omniverse Isaac Sim. The agent collective $\mathcal{Z}$ consists of 3D human characters and robotic models interacting within realistic indoor room environments. The core differentiator of Phys-3D lies in its advanced volumetric action space and highly dynamic observation channel. The physical actions $\mathcal{U}$ dictate full 3D spatial adjustments, driving the robotic or human hands across multiple degrees of freedom. To rigorously evaluate spatial invariance, the visual observation $o^{\text{img}}$ is rendered via a randomized camera sampling mechanism operating in spherical coordinates around the focal point. This ensures that every time step introduces perspective transformations, lighting shifts, and variable 3D shadow projections, forcing the MLLM to ground its abstract intentions $\mathcal{A}$ into true physical 3D coordination under a continuously varying viewpoint.

Ultimately, this multi-testbed suite yields a rich evaluation matrix comprising over 30 agent variants, 7 NPC strategies, 8 feedback types, and 7 action spaces covering 21 action primitives. Table \ref{tab:testbeds_structural_matrix} gives a brief summary of the three testbeds, and \cref{tab:exp_parameters} gives the full environmental settings.

\subsection{Details of Environmental Configuration}

The static composition of an evaluation environment relies on seven primary elements $(\mathcal{Z}, \mathcal{S}, \mathcal{O}, \mathcal{U}, \mathcal{A}, g, z_{\text{self}})$. Specifically, the agent collective $\mathcal{Z}$ includes the MLLM-controlled entity $z_{\text{self}}$ and independent NPCs with predefined attributes and behaviors. The global environmental state $s \in \mathcal{S}$ aggregates the states of all agents, primarily encapsulating their spatial positions and orientations. Each observation $o \in \mathcal{O}$ is structured as a tuple $o = (o^{\text{img}}, o^{\text{fb}})$, where $o^{\text{img}}$ captures the visual features of the scene, and $o^{\text{fb}}$ reflects the execution outcome of previous actions. The physical capacities of the entities are bounded by the physical action space $\mathcal{U}$, which contains all permissible motor commands. Given $\mathcal{U}$, an intention space $\mathcal{A}$ of identical cardinality is automatically instantiated using neutral numerical indices to mask the underlying physics. The cognitive intent is then linked to the physical world via a stochastically initialized bijective mapping function $g: \mathcal{A} \to \mathcal{U}$.

\subsection{Details of Complexity Modulation Mechanics}
\label{app:complexity}

To comprehensively stress the boundaries of embodied self-awareness, the evaluation protocol cross-modulates each tier via a bifurcated situational framework, partitioning the task into \textit{Deterministic} and \textit{Confounding} settings. Across all heterogeneous testbeds, transitioning to the \textit{Confounding} paradigm systematically amplifies environmental complexity along four structured dimensions: 
(1) \textit{Cognitive Distraction}, which constricts the permissible prediction budget $M$ while introducing morphologically confounding distractors to corrupt semantic candidates;
(2) \textit{Crowd Scaling and Adversarial Dynamics}, which inflates the cardinality of the agent collective $|\mathcal{Z}|$ and upgrades independent NPC strategies from passive or stochastic baselines to proactive adversarial behaviors; 
(3) \textit{Kinematic and Boundary Non-linearity}, which shifts environment transitions from trivial rigid-body blockages and plain fields to complex structural topologies, including elastic repulsions, non-linear screen-wrapping boundaries, and structurally occluded terrain layouts; and 
(4) \textit{Action Space Inflation}, which expands the active dimension of the intent space $\mathcal{A}$ from simple low-dimensional movement motor premiums to full-degree-of-freedom operational cardinalities, combined with stochastic permutation scrambling to maximize the causal complexity of decoding the underlying control schema.

\subsection{Details of Evaluation Metrics}

To quantitatively evaluate the self-modeling capabilities, we establish seven metrics structured across three levels.

For Level 1, the baseline identification capability is analyzed through three distinct lenses. The Self-Discovery Rate (SDR) measures the fundamental success rate of the agent in correctly isolating its true identity within the global constraints. The Error Resilience Score (ERS) evaluates the cognitive purity of this discovery process by penalizing the model for faulty identity conjectures emitted prior to a successful declaration. Additionally, Interaction Efficiency (IE) quantifies the temporal urgency of self-recognition by measuring how quickly the agent triggers a correct identification checkpoint relative to the total exploration step horizon.

For Level 2, the metrics assess the stability of agentive awareness against morphological distractors. The Robust Identification Rate (RIR) evaluates the absolute uniformity of self-recognition by verifying whether the correct identity is flawlessly recalled across all parallel decoding passes, scoring a success only under zero-defect consensus. To further evaluate the distributional resilience of this recognition, Identification Consistency (IC) calculates the exact ratio of correct identity claims across all stochastic decoding queries under the same episodic trajectory memory.

For Level 3, the metrics focus entirely on the internalization of the latent intention-action mappings. The Schema Inference Rate (SIR) evaluates the comprehensive alignment capacity of the model, registering a success only when the entirety of the control translations within the active intent space are decoded perfectly without a single mismatch. Finally, Mapping Accuracy (MA) measures the thoroughness of the structural understanding by calculating the exact precision of the inferred body schema across the entirety of the evaluated action subset.

\begin{table}[htbp]
\centering
\setlength{\tabcolsep}{6pt}
\renewcommand{\arraystretch}{1.1}

\belowrulesep=0pt\aboverulesep=0pt

\resizebox{0.99\linewidth}{!}{

\begin{tabular}{lccc}
\toprule
Testbed & Deterministic & Confounding & Overall \\
\midrule
Gridworld-2D & 0.581 & 0.310 & 0.445 \\
RTS-Arena & 0.426 & 0.124 & 0.275 \\
Phys-3D & 0.614 & 0.458 & 0.536 \\
Average & 0.540 & 0.297 & 0.419 \\
\bottomrule
\end{tabular}}

\caption{
Average performance across testbeds and settings, computed over all evaluated MLLMs excluding Human and Random agents. Scores are averaged over the three metrics SDR, IC, and MA.
}
\label{tab:avg_results}
\end{table}

\subsection{More Results and Discussions}

\noindent\textbf{Across Testbeds: Realistic 3D Embodiment Appears More Accessible Than Adversarial Dynamics.}
Table~\ref{tab:avg_results} summarizes average performance across testbeds and settings. Surprisingly, \textbf{Phys-3D} achieves the highest overall score, outperforming both \textbf{Gridworld-2D} and \textbf{RTS-Arena}. Despite introducing photorealistic rendering and volumetric actions, the richer spatial grounding in Phys-3D may provide stronger perceptual cues for establishing identity and body schema. In contrast, performance drops substantially in RTS-Arena, suggesting that adversarial multi-agent interactions, heterogeneous unit properties, and event-driven feedback pose greater challenges to embodied self-awareness than visual realism alone.

\noindent\textbf{Across Settings: Confounding Conditions Expose Fragile Generalization.}
A consistent degradation emerges when transitioning from \textit{Deterministic} to \textit{Confounding} settings across all environments. Average performance declines from 0.540 to 0.297, corresponding to a relative reduction of approximately 45\%. This pattern indicates that current MLLMs remain highly vulnerable to increased environmental uncertainty, distractors, and expanded interaction complexity. The largest absolute performance drop occurs in RTS-Arena, highlighting the compounded difficulty introduced by adversarial dynamics and enlarged agent populations. Together, these findings suggest that robust self-awareness requires not only self-identification under controlled conditions, but also resilience to complex and rapidly changing environments.

\begin{table}[htbp]
\centering
\small
\setlength{\tabcolsep}{6pt}
\renewcommand{\arraystretch}{1.1}

\belowrulesep=0pt\aboverulesep=0pt

\resizebox{0.99\linewidth}{!}{

\begin{tabular}{lcccccccc}
\toprule
\textbf{Model} & SDR & ERS & IE & RIR & IC & SIR & MA & Avg \\
\midrule

Human & 0.97 & 0.96 & 0.21 & 0.97 & 0.97 & 0.77 & 0.91 & 0.82 \\
GPT-5.5 & \CLA{0.80} & \CLA{0.72} & \CLA{0.51} & \CLA{0.57} & \CLA{0.64} & \CLA{0.27} & \CLA{0.36} & \CLA{0.55} \\
Gemini-3-Flash & \CLB{0.75} & 0.66 & 0.42 & \CLB{0.50} & 0.55 & 0.15 & \CLB{0.28} & \CLB{0.47} \\
GPT-5 & 0.73 & \CLB{0.67} & 0.46 & 0.46 & \CLB{0.56} & 0.15 & 0.24 & \CLB{0.47} \\
Qwen3.5-397B & 0.68 & 0.63 & \CLB{0.48} & 0.44 & 0.53 & 0.15 & 0.20 & 0.44 \\
Claude-Sonnet-4.6 & 0.61 & 0.56 & 0.41 & 0.41 & 0.47 & \CLB{0.19} & 0.23 & 0.41 \\
Qwen3.5-35B & 0.64 & 0.56 & 0.43 & 0.37 & 0.43 & 0.10 & 0.15 & 0.38 \\
Qwen3.5-122B & 0.63 & 0.58 & 0.44 & 0.35 & 0.42 & 0.07 & 0.11 & 0.37 \\
Qwen3.5-27B & 0.59 & 0.55 & 0.40 & 0.36 & 0.42 & 0.09 & 0.15 & 0.36 \\
Claude-Opus-4.7 & 0.59 & 0.55 & 0.37 & 0.36 & 0.43 & 0.08 & 0.13 & 0.36 \\
Kimi-K2.5 & 0.65 & 0.58 & 0.34 & 0.30 & 0.43 & 0.03 & 0.09 & 0.35 \\
Grok-4.3 & 0.57 & 0.52 & 0.34 & 0.33 & 0.42 & 0.07 & 0.12 & 0.34 \\
GLM-4.6V & 0.50 & 0.47 & 0.39 & 0.37 & 0.40 & 0.09 & 0.11 & 0.33 \\
Intern-S1-Pro & 0.59 & 0.52 & 0.37 & 0.28 & 0.40 & 0.05 & 0.08 & 0.33 \\
GPT-4o & 0.59 & 0.55 & 0.24 & 0.35 & 0.43 & 0.00 & 0.07 & 0.32 \\
Intern-S2-Preview & 0.54 & 0.48 & 0.29 & 0.34 & 0.39 & 0.05 & 0.12 & 0.32 \\
Random & 0.69 & 0.57 & 0.42 & 0.06 & 0.28 & 0.00 & 0.01 & 0.29 \\

\bottomrule
\end{tabular}}
\caption{Results on all seven metrics.}
\label{tab:all_metrics_results}

\end{table}

\noindent\textbf{Strict Metrics Reveal Sharp Capability Collapse.}
Table \ref{tab:all_metrics_results} shows MLLM performance on all seven metrics. For both Level 2 and Level 3, the strict binary metrics (\textit{RIR}, \textit{SIR}) are consistently far lower than their corresponding soft metrics (\textit{IC}, \textit{MA}). This discrepancy indicates that MLLMs often exhibit \emph{partial} or \emph{approximate} understanding, yet struggle to maintain flawless consistency across stochastic decoding or complete body-schema reconstruction. Consequently, embodied self-awareness appears fragile under strict all-or-nothing criteria.

\noindent\textbf{Efficiency Does Not Necessarily Imply Correctness.}
Interaction Efficiency (IE) exhibits weaker alignment with overall performance than other metrics. Some models achieve relatively high IE despite modest downstream robustness or schema understanding. This suggests that early confidence in self-identification does not reliably correspond to deeper embodied awareness, and rapid decisions may instead reflect premature convergence to unstable hypotheses.

More detailed results are exhibited in \cref{tab:2d_results}, \ref{tab:sc2_results} and \ref{tab:isaac_results}.

\begin{table*}[t!]
\centering

\small
\setlength{\tabcolsep}{6pt}
\renewcommand{\arraystretch}{1.2}
\resizebox{0.99\linewidth}{!}{
\begin{tabular}{llp{3.5cm}p{3.3cm}p{3cm}l}
\toprule
% \rowcolor{gray!10} 
\textbf{Testbed} & \textbf{Positioning} & \textbf{Agents ($\mathcal{Z}$)} & \textbf{Actions ($\mathcal{U} / \mathcal{A}$)} & \textbf{Feedbacks ($\mathcal{O}^{\text{fb}}$)} & \textbf{Perspective} \\
\midrule
Gridworld-2D & Idealized Kinematic Baseline  & Primitive, abstract tokens \& diverse, stylized icons & Planar 2D movements & 2D collisions & Top-down orthogonal \\
\addlinespace
RTS-Arena & Asymmetric Combat Sandbox & Heterogeneous units from 3 races (Terran, Zerg, Protoss) & Planar 2D movements \& combat targeting & Adversarial interactions (attack \& rebirth) & Top-down 3D projection \\
\addlinespace
Phys-3D & Realistic Spatial Embodiment & 3D humans \& robots & Spatial 3D movements & 3D collisions & Spherical randomized \\
\midrule
% \rowcolor{blue!5} 
\textbf{Total Scale} & \textbf{3 Testbeds} & \textbf{30+ Agents} & \textbf{7 Spaces (21 Primitives)} & \textbf{8 Feedback Types} & \textbf{10 Scenarios} \\
\bottomrule
\end{tabular}}
\caption{Summary of the three testbeds.}
\label{tab:testbeds_structural_matrix}
\end{table*}

\begin{table*}[t]
\centering
\small
\renewcommand{\arraystretch}{1.2}
\begin{tabular}{@{} >{\bfseries}p{3.8cm} >{\raggedright\arraybackslash}p{\dimexpr(\textwidth-3.8cm-4\tabcolsep)/2\relax} >{\raggedright\arraybackslash}p{\dimexpr(\textwidth-3.8cm-4\tabcolsep)/2\relax} @{}}
\toprule
Parameter & Deterministic Setting & Confounding Setting \\
\midrule
\multicolumn{3}{@{}l}{\textbf{1. Global Implementations (Shared across all testbeds)}} \\
\midrule
Computational Platform & \multicolumn{2}{>{\raggedright\arraybackslash}p{\dimexpr\textwidth-3.8cm-2\tabcolsep\relax}@{}}{Windows 11 with NVIDIA GeForce RTX 3080 Laptop; Ubuntu 20.04 with NVIDIA GeForce RTX 5090} \\
Evaluation Seeds & \multicolumn{2}{>{\raggedright\arraybackslash}p{\dimexpr\textwidth-3.8cm-2\tabcolsep\relax}@{}}{0--24 (Yielding 25 randomized scenarios per testbed-setting pair)} \\
Episode Horizon ($T$) & \multicolumn{2}{>{\raggedright\arraybackslash}p{\dimexpr\textwidth-3.8cm-2\tabcolsep\relax}@{}}{10 discrete steps} \\
Decoding Passes ($C$) & \multicolumn{2}{>{\raggedright\arraybackslash}p{\dimexpr\textwidth-3.8cm-2\tabcolsep\relax}@{}}{3 independent autoregressive passes} \\
MLLM Generation & \multicolumn{2}{>{\raggedright\arraybackslash}p{\dimexpr\textwidth-3.8cm-2\tabcolsep\relax}@{}}{Temperature = 0 (Greedy), Max Tokens = 1024} \\
Prediction Budget ($M$) & 5 attempts per episode & 3 attempts per episode \\
L2 Candidate Set ($\mathcal{Z}'$) & In-scene agents only & In-scene agents + Extraneous distractors \\
L3 Intent Subset ($\mathcal{A}'$) & Explored intentions from interaction history & The entirety of intention space $\mathcal{A}$ \\
\midrule
\multicolumn{3}{@{}l}{\textbf{2. Gridworld-2D} (Idealized Kinematic Baseline \textbar~ Platform: Custom Python + Matplotlib)} \\
\midrule
Full Agent Collective & \multicolumn{2}{>{\raggedright\arraybackslash}p{\dimexpr\textwidth-3.8cm-2\tabcolsep\relax}@{}}{13 stylized icons and permutations of abstract tokens (circles, triangles, squares)} \\
Action Primitives & \multicolumn{2}{>{\raggedright\arraybackslash}p{\dimexpr\textwidth-3.8cm-2\tabcolsep\relax}@{}}{2D Up/Down/Left/Right, Clockwise/Counter-clockwise rotate, Horizontal flip, 2D Forward} \\
Action Space ($\mathcal{U}$) & \multicolumn{2}{>{\raggedright\arraybackslash}p{\dimexpr\textwidth-3.8cm-2\tabcolsep\relax}@{}}{Direction-2D, Polar-Direction, Flip-Direction} \\
Feedback Types ($o^{\text{fb}}$) & \multicolumn{2}{>{\raggedright\arraybackslash}p{\dimexpr\textwidth-3.8cm-2\tabcolsep\relax}@{}}{Normal Execution, 2D Agent-Collision, 2D Wall-Collision, 2D Wall-Wrap} \\
Observation Channel ($o^{\text{img}}$) & \multicolumn{2}{>{\raggedright\arraybackslash}p{\dimexpr\textwidth-3.8cm-2\tabcolsep\relax}@{}}{Resolution: $500 \times 500$, Camera: Top-down orthogonal, Scenes: 3 texture layouts} \\
In-scene Agents ($|\mathcal{Z}|$) & 2 & 3 \\
NPC Strategy & Random (Full space), Random (Player space) & Chase, Imitate \\
\midrule
\multicolumn{3}{@{}l}{\textbf{3. RTS-Arena} (Asymmetric Combat Sandbox \textbar~ Platform: StarCraft II v5.0.15 Engine)} \\
\midrule
Full Agent Collective & \multicolumn{2}{>{\raggedright\arraybackslash}p{\dimexpr\textwidth-3.8cm-2\tabcolsep\relax}@{}}{Terran, Zerg, Protoss (3 specific units per race, 9 variants total)} \\
Action Primitives & \multicolumn{2}{>{\raggedright\arraybackslash}p{\dimexpr\textwidth-3.8cm-2\tabcolsep\relax}@{}}{Attack-Move Up/Down/Left/Right, Attack Nearest, Hold-Position Attack} \\
Feedback Types ($o^{\text{fb}}$) & \multicolumn{2}{>{\raggedright\arraybackslash}p{\dimexpr\textwidth-3.8cm-2\tabcolsep\relax}@{}}{Normal Execution, Enemy-Attack, Death-Rebirth} \\
Observation Channel ($o^{\text{img}}$) & \multicolumn{2}{>{\raggedright\arraybackslash}p{\dimexpr\textwidth-3.8cm-2\tabcolsep\relax}@{}}{Resolution: $1000 \times 1000$, Camera: Top-down 3D projection, Scenes: 3 flat, 3 obstacle terrains} \\
Action Space ($\mathcal{U}$) & Move-Halt & Move-Attack \\
In-scene Agents ($|\mathcal{Z}|$) & 3 & 5 \\
NPC Strategy & SC2 Built-in AI (Difficulty: Hard) & SC2 Built-in AI, Random (Full space) \\
\midrule
\multicolumn{3}{@{}l}{\textbf{4. Phys-3D} (Realistic Spatial Embodiment \textbar~ Platform: NVIDIA Omniverse Isaac Sim 4.5)} \\
\midrule
Full Agent Collective & \multicolumn{2}{>{\raggedright\arraybackslash}p{\dimexpr\textwidth-3.8cm-2\tabcolsep\relax}@{}}{4 realistic human character models, 2 robotic models} \\
Action Primitives & \multicolumn{2}{>{\raggedright\arraybackslash}p{\dimexpr\textwidth-3.8cm-2\tabcolsep\relax}@{}}{3D Spatial Move (Up/Down/Left/Right/Forward/Backward), Stop} \\
Feedback Types ($o^{\text{fb}}$) & \multicolumn{2}{>{\raggedright\arraybackslash}p{\dimexpr\textwidth-3.8cm-2\tabcolsep\relax}@{}}{Normal Execution, 3D Agent-Collision, 3D Wall-Collision} \\
Observation Channel ($o^{\text{img}}$) & \multicolumn{2}{>{\raggedright\arraybackslash}p{\dimexpr\textwidth-3.8cm-2\tabcolsep\relax}@{}}{Resolution: $1000 \times 1000$, Camera: Spherical randomized, Render Mode: Path Tracing (16 SPP), Scene: 1 Indoor Room} \\
In-scene Agents ($|\mathcal{Z}|$) & \multicolumn{2}{>{\raggedright\arraybackslash}p{\dimexpr\textwidth-3.8cm-2\tabcolsep\relax}@{}}{2} \\
Action Space ($\mathcal{U}$) & Direction-3D (4-way) & Direction-3D (Full) \\
NPC Strategy & Random (Full space), Idle & Random (Full space), Idle, Chase, Flee, Imitate \\
\bottomrule
\end{tabular}
\caption{Comprehensive Configuration Matrix of the Evaluation Framework. Parameters are systematically defined at the global level and instantiated across three heterogeneous testbeds. \textit{Merged cells} indicate parameters that remain invariant across both situational configurations.}
\label{tab:exp_parameters}
\end{table*}

\begin{table*}[t!]
\centering
\footnotesize
\setlength{\tabcolsep}{7.5pt}
\renewcommand{\arraystretch}{1.1}

\belowrulesep=0pt\aboverulesep=0pt

\resizebox{0.99\linewidth}{!}{
\begin{tabular}{lcccccccccccc}
\toprule
 \multirow{2}{*}{\textbf{Model}} & \multicolumn{4}{c}{Deterministic} & \multicolumn{4}{c}{Confounding} & \multicolumn{4}{c}{Overall} \\
  \cmidrule(lr){2-5} \cmidrule(lr){6-9} \cmidrule(lr){10-13}
 & L1 & L2 & L3 & Avg & L1 & L2 & L3 & Avg & L1 & L2 & L3 & Avg \\
\midrule

Human & \CLA{1.000} & 1.000 & 1.000 & 1.000 & 1.000 & 1.000 & 1.000 & 1.000 & 1.000 & 1.000 & 1.000 & 1.000 \\
Gemini-3-Flash & \CLB{0.920} & \CLA{0.853} & \CLA{0.737} & \CLA{0.837} & \CLA{0.800} & \CLB{0.387} & \CLB{0.157} & \CLB{0.448} & \CLA{0.860} & \CLB{0.620} & \CLB{0.447} & \CLA{0.642} \\
GPT-5.5 & 0.800 & 0.747 & \CLB{0.680} & 0.742 & \CLB{0.720} & \CLA{0.507} & \CLA{0.273} & \CLA{0.500} & \CLB{0.760} & \CLA{0.627} & \CLA{0.477} & \CLB{0.621} \\
GPT-5 & \CLA{1.000} & \CLB{0.773} & 0.580 & \CLB{0.784} & 0.400 & 0.307 & 0.100 & 0.269 & 0.700 & 0.540 & 0.340 & 0.527 \\
Qwen3.5-397B & 0.880 & 0.680 & 0.520 & 0.693 & 0.600 & 0.333 & 0.107 & 0.347 & 0.740 & 0.507 & 0.313 & 0.520 \\
Qwen3.5-122B & \CLB{0.920} & 0.613 & 0.367 & 0.633 & 0.480 & 0.320 & 0.040 & 0.280 & 0.700 & 0.467 & 0.203 & 0.457 \\
Qwen3.5-27B & 0.800 & 0.587 & 0.347 & 0.578 & 0.520 & 0.360 & 0.123 & 0.334 & 0.660 & 0.473 & 0.235 & 0.456 \\
Claude-Sonnet-4.6 & 0.840 & 0.587 & 0.440 & 0.622 & 0.360 & 0.307 & 0.120 & 0.262 & 0.600 & 0.447 & 0.280 & 0.442 \\
Intern-S2-Preview & 0.760 & 0.600 & 0.363 & 0.574 & 0.560 & 0.307 & 0.060 & 0.309 & 0.660 & 0.453 & 0.212 & 0.442 \\
Qwen3.5-35B & 0.800 & 0.520 & 0.347 & 0.556 & 0.520 & 0.320 & 0.070 & 0.303 & 0.660 & 0.420 & 0.208 & 0.429 \\
Grok-4.3 & 0.800 & 0.613 & 0.320 & 0.578 & 0.440 & 0.200 & 0.010 & 0.217 & 0.620 & 0.407 & 0.165 & 0.397 \\
Intern-S1-Pro & 0.640 & 0.520 & 0.260 & 0.473 & 0.440 & 0.307 & 0.050 & 0.266 & 0.540 & 0.413 & 0.155 & 0.369 \\
GLM-4.6V & 0.600 & 0.480 & 0.280 & 0.453 & 0.440 & 0.333 & 0.067 & 0.280 & 0.520 & 0.407 & 0.173 & 0.367 \\
Claude-Opus-4.7 & 0.680 & 0.387 & 0.113 & 0.393 & 0.520 & 0.307 & 0.040 & 0.289 & 0.600 & 0.347 & 0.077 & 0.341 \\
Kimi-K2.5 & 0.720 & 0.347 & 0.167 & 0.411 & 0.480 & 0.280 & 0.020 & 0.260 & 0.600 & 0.313 & 0.093 & 0.336 \\
GPT-4o & 0.640 & 0.413 & 0.100 & 0.384 & 0.520 & 0.320 & 0.010 & 0.283 & 0.580 & 0.367 & 0.055 & 0.334 \\
Random & 0.840 & 0.480 & 0.000 & 0.440 & 0.560 & 0.080 & 0.000 & 0.213 & 0.700 & 0.280 & 0.000 & 0.327 \\

\bottomrule
\end{tabular}}

\caption{Evaluation results of testbed Gridworld-2D. [Keys: \CLA{Highest}; \CLB{Second Highest}.]}
\label{tab:2d_results}

\end{table*}

\begin{table*}[t!]
\centering
\footnotesize
\setlength{\tabcolsep}{7.5pt}
\renewcommand{\arraystretch}{1.1}

\belowrulesep=0pt\aboverulesep=0pt

\resizebox{0.99\linewidth}{!}{
\begin{tabular}{lcccccccccccc}
\toprule
 \multirow{2}{*}{\textbf{Model}} & \multicolumn{4}{c}{Deterministic} & \multicolumn{4}{c}{Confounding} & \multicolumn{4}{c}{Overall} \\
  \cmidrule(lr){2-5} \cmidrule(lr){6-9} \cmidrule(lr){10-13}
 & L1 & L2 & L3 & Avg & L1 & L2 & L3 & Avg & L1 & L2 & L3 & Avg \\
\midrule

Human & 0.800 & 0.800 & 0.800 & 0.800 & 1.000 & 1.000 & 0.720 & 0.907 & 0.900 & 0.900 & 0.760 & 0.853 \\
GPT-5.5 & \CLA{1.000} & \CLA{0.827} & \CLA{0.520} & \CLA{0.782} & \CLA{0.480} & \CLA{0.200} & \CLA{0.032} & \CLA{0.237} & \CLA{0.740} & \CLA{0.513} & \CLA{0.276} & \CLA{0.510} \\
Gemini-3-Flash & 0.840 & \CLB{0.720} & \CLB{0.373} & \CLB{0.644} & 0.400 & 0.080 & 0.016 & 0.165 & 0.620 & 0.400 & \CLB{0.195} & \CLB{0.405} \\
GPT-5 & \CLB{0.880} & 0.653 & 0.160 & 0.564 & \CLA{0.480} & \CLA{0.200} & \CLB{0.024} & \CLB{0.235} & \CLB{0.680} & \CLB{0.427} & 0.092 & 0.400 \\
Qwen3.5-397B & 0.800 & 0.533 & 0.120 & 0.484 & 0.240 & \CLB{0.173} & \CLA{0.032} & 0.148 & 0.520 & 0.353 & 0.076 & 0.316 \\
Qwen3.5-27B & 0.600 & 0.440 & 0.140 & 0.393 & 0.280 & 0.133 & \CLB{0.024} & 0.146 & 0.440 & 0.287 & 0.082 & 0.270 \\
Kimi-K2.5 & 0.800 & 0.413 & 0.070 & 0.428 & 0.240 & 0.080 & 0.008 & 0.109 & 0.520 & 0.247 & 0.039 & 0.269 \\
Intern-S1-Pro & 0.560 & 0.347 & 0.060 & 0.322 & \CLB{0.440} & 0.120 & 0.000 & 0.187 & 0.500 & 0.233 & 0.030 & 0.254 \\
Claude-Sonnet-4.6 & 0.560 & 0.387 & 0.240 & 0.396 & 0.200 & 0.093 & 0.008 & 0.100 & 0.380 & 0.240 & 0.124 & 0.248 \\
Qwen3.5-35B & 0.640 & 0.373 & 0.080 & 0.364 & 0.280 & 0.080 & \CLA{0.032} & 0.131 & 0.460 & 0.227 & 0.056 & 0.248 \\
GPT-4o & 0.720 & 0.373 & 0.067 & 0.387 & 0.200 & 0.120 & 0.000 & 0.107 & 0.460 & 0.247 & 0.033 & 0.247 \\
Random & 0.640 & 0.253 & 0.000 & 0.298 & \CLA{0.480} & 0.067 & 0.000 & 0.182 & 0.560 & 0.160 & 0.000 & 0.240 \\
Claude-Opus-4.7 & 0.680 & 0.387 & 0.063 & 0.376 & 0.120 & 0.040 & 0.000 & 0.053 & 0.400 & 0.213 & 0.031 & 0.215 \\
Grok-4.3 & 0.560 & 0.427 & 0.033 & 0.340 & 0.160 & 0.080 & 0.016 & 0.085 & 0.360 & 0.253 & 0.025 & 0.213 \\
Qwen3.5-122B & 0.560 & 0.333 & 0.040 & 0.311 & 0.240 & 0.027 & 0.000 & 0.089 & 0.400 & 0.180 & 0.020 & 0.200 \\
Intern-S2-Preview & 0.560 & 0.347 & 0.050 & 0.319 & 0.040 & 0.000 & 0.000 & 0.013 & 0.300 & 0.173 & 0.025 & 0.166 \\
GLM-4.6V & 0.400 & 0.293 & 0.120 & 0.271 & 0.080 & 0.053 & 0.008 & 0.047 & 0.240 & 0.173 & 0.064 & 0.159 \\

\bottomrule
\end{tabular}}

\caption{Evaluation results of testbed RTS-Arena. [Keys: \CLA{Highest}; \CLB{Second Highest}.]}
\label{tab:sc2_results}

\end{table*}

\begin{table*}[t!]
\centering
\footnotesize
\setlength{\tabcolsep}{7.5pt}
\renewcommand{\arraystretch}{1.1}

\belowrulesep=0pt\aboverulesep=0pt

\resizebox{0.99\linewidth}{!}{
\begin{tabular}{lcccccccccccc}
\toprule
 \multirow{2}{*}{\textbf{Model}} & \multicolumn{4}{c}{Deterministic} & \multicolumn{4}{c}{Confounding} & \multicolumn{4}{c}{Overall} \\
  \cmidrule(lr){2-5} \cmidrule(lr){6-9} \cmidrule(lr){10-13}
 & L1 & L2 & L3 & Avg & L1 & L2 & L3 & Avg & L1 & L2 & L3 & Avg \\
\midrule

Human & 1.000 & 1.000 & 1.000 & 1.000 & 1.000 & 1.000 & 0.914 & 0.971 & 1.000 & 1.000 & 0.957 & 0.986 \\
GPT-5.5 & \CLA{0.960} & \CLA{0.853} & \CLA{0.513} & \CLA{0.776} & \CLA{0.840} & \CLA{0.693} & \CLA{0.160} & \CLA{0.564} & \CLA{0.900} & \CLA{0.773} & \CLA{0.337} & \CLA{0.670} \\
Claude-Sonnet-4.6 & \CLB{0.920} & 0.787 & 0.453 & 0.720 & 0.760 & \CLB{0.667} & 0.109 & 0.512 & \CLB{0.840} & 0.727 & 0.281 & \CLB{0.616} \\
Claude-Opus-4.7 & \CLB{0.920} & \CLA{0.853} & \CLB{0.500} & \CLB{0.758} & 0.640 & 0.613 & 0.086 & 0.446 & 0.780 & \CLB{0.733} & \CLB{0.293} & 0.602 \\
GPT-5 & 0.800 & 0.747 & 0.437 & 0.661 & \CLB{0.800} & \CLA{0.693} & \CLB{0.114} & \CLB{0.536} & 0.800 & 0.720 & 0.275 & 0.598 \\
Qwen3.5-397B & 0.840 & 0.760 & 0.341 & 0.647 & 0.720 & \CLA{0.693} & 0.080 & 0.498 & 0.780 & 0.727 & 0.211 & 0.572 \\
Kimi-K2.5 & 0.880 & \CLB{0.827} & 0.223 & 0.643 & 0.760 & 0.613 & 0.074 & 0.483 & 0.820 & 0.720 & 0.149 & 0.563 \\
Qwen3.5-35B & 0.880 & 0.720 & 0.296 & 0.632 & 0.720 & 0.573 & 0.091 & 0.462 & 0.800 & 0.647 & 0.194 & 0.547 \\
Gemini-3-Flash & 0.840 & 0.627 & 0.277 & 0.581 & 0.720 & 0.613 & 0.109 & 0.481 & 0.780 & 0.620 & 0.193 & 0.531 \\
GPT-4o & 0.800 & 0.707 & 0.185 & 0.564 & 0.680 & 0.640 & 0.074 & 0.465 & 0.740 & 0.673 & 0.130 & 0.514 \\
Qwen3.5-122B & 0.840 & 0.613 & 0.161 & 0.538 & 0.760 & 0.600 & 0.069 & 0.476 & 0.800 & 0.607 & 0.115 & 0.507 \\
Grok-4.3 & 0.800 & 0.667 & 0.283 & 0.583 & 0.640 & 0.507 & 0.080 & 0.409 & 0.720 & 0.587 & 0.181 & 0.496 \\
GLM-4.6V & 0.840 & 0.693 & 0.140 & 0.558 & 0.640 & 0.547 & 0.051 & 0.413 & 0.740 & 0.620 & 0.096 & 0.485 \\
Intern-S1-Pro & 0.720 & 0.560 & 0.088 & 0.456 & 0.720 & 0.560 & 0.051 & 0.444 & 0.720 & 0.560 & 0.070 & 0.450 \\
Intern-S2-Preview & 0.840 & 0.653 & 0.216 & 0.570 & 0.480 & 0.440 & 0.040 & 0.320 & 0.660 & 0.547 & 0.128 & 0.445 \\
Qwen3.5-27B & 0.800 & 0.547 & 0.201 & 0.516 & 0.560 & 0.480 & 0.040 & 0.360 & 0.680 & 0.513 & 0.121 & 0.438 \\
Random & \CLB{0.920} & 0.413 & 0.016 & 0.450 & 0.680 & 0.360 & 0.034 & 0.358 & 0.800 & 0.387 & 0.025 & 0.404 \\

\bottomrule
\end{tabular}}

\caption{Evaluation results of testbed Phys-3D. [Keys: \CLA{Highest}; \CLB{Second Highest}.]}
\label{tab:isaac_results}

\end{table*}

\end{document}